\documentclass[11pt]{article}
\usepackage{acl}
\usepackage{times}
\usepackage{latexsym}
\usepackage[T1]{fontenc}
\usepackage[utf8]{inputenc}
\usepackage{microtype}
\usepackage{inconsolata}
\usepackage{graphicx}
\graphicspath{{figures/}}
\usepackage{booktabs}
\usepackage{amsmath}
\usepackage{amssymb}
\usepackage{multirow}
\usepackage{array}
\usepackage{url}
\usepackage{hyperref}
\usepackage{xcolor}
\usepackage{enumitem}
\setlist{nosep}
\hypersetup{colorlinks=true,citecolor=blue,linkcolor=blue,urlcolor=blue}
\newcommand{\dLPD}{\Delta\mathrm{LPD}}

\title{Lexical Predictability Shapes Scanpath Dynamics in Japanese Reading}
\author{Masayuki Asahara\\
National Institute for Japanese Language and Linguistics\\
\texttt{masayu-a@ninjal.ac.jp}}

\begin{document}
\maketitle
\begin{abstract}
Most eye-tracking studies of reading reduce gaze behavior to local duration measures, although natural reading unfolds as a sequence of advances, skips, regressions, and revisits. I analyze Japanese newspaper reading at multiple levels: local bunsetsu processing, finite and Bayesian latent-state models, covariate-conditioned state transitions, and directly observed movement classes. The data comprise 29 readers, 142 sessions, 64 articles, 3,391 scanpaths, 128,435 visits, and 175,166 visit-to-visit transitions. Higher-frequency bunsetsu are read substantially faster (first visit: $-15.02\%$; total dwell: $-24.46\%$) and are less likely to be revisited (OR=.648), yet they are \emph{more} likely to serve as the source of a regression (OR=1.231) and less likely to be its target (OR=.658). Thus local ease does not imply a uniformly forward scanpath. Finite HMM/HSMM analyses improve up to the upper search bound $K=15$, but HMMs generalize better than HSMMs to unseen readers and articles. Bayesian nonparametric models achieve good posterior predictive fit under mixed emissions, while effective state complexity continues to increase and state identities remain unstable across initializations. Treating latent states as predictive representations rather than fixed cognitive categories, a $K=5$ conditioned HMM shows incremental held-out value for frequency plus surprisal beyond length, trial, line, and column controls (participant: $\dLPD=+70.85$; article: $+56.48$). A state-free first-order observed-movement model yields the same qualitative conclusion after conditioning on the previous movement class (participant: $+252.01$; article: $+231.81$). Frequency and surprisal therefore predict not only how long a region is read but also how gaze dynamics change next, while the form of that information depends on the representation being predicted.
\end{abstract}

\section{Introduction}
Eye movements in reading are sequential. A reader may inspect a region briefly and move forward, skip over intervening material, regress to an earlier region, or leave and later revisit the same text. Classic measures such as first-fixation duration, first-pass time, and total reading time are indispensable for psycholinguistic inference \citep{rayner1998,rayner2009}, but aggregation can discard the ordering information that defines the scanpath itself.

Lexical frequency and contextual predictability are among the strongest predictors of reading behavior. Frequency effects are robust in eye-tracking, while surprisal provides an information-theoretic link between contextual probability and processing difficulty \citep{hale2001,levy2008,smithlevy2013,goodkindbicknell2018,wilcox2023}. Mechanistic eye-movement models likewise connect lexical processing to saccade timing and targeting \citep{reichle1998ez,engbert2005swift}. Yet a shorter reading time does not logically entail a more forward next movement: the source of a regression, the target of a regression, the probability of later revisit, and the distance of the next saccade are distinct outcomes.

The present study therefore asks three questions. \textbf{RQ1} asks where frequency appears in the scanpath beyond local duration. \textbf{RQ2} asks whether finite HMM/HSMM and Bayesian nonparametric models support a stable inventory of latent gaze-control modes. \textbf{RQ3} asks whether frequency and surprisal improve prediction of the \emph{next} gaze dynamics for unseen readers and unseen articles, both with and without latent states.

The central methodological distinction is between \emph{predictive usefulness} and \emph{cognitive identification}. A latent representation may be useful for compressing and predicting gaze sequences even if the number and labels of latent states are not uniquely recoverable. Conversely, a predictor can improve held-out prediction without implying a causal effect. I therefore place participant-held-out and article-held-out log predictive density at the center of the sequential analyses, and I use state-free observed-movement models as a complementary robustness check.

\section{Related Work}
\paragraph{Lexical information and reading.}
Frequency and predictability affect fixation durations and other eye-movement measures in natural reading \citep{kliegl2006,demberg2008}. Surprisal-based accounts connect word probability to processing cost \citep{hale2001,levy2008}, and language-model quality has been linked to psychometric predictive power \citep{goodkindbicknell2018,wilcox2023}. The present work differs by treating regressions, revisits, and transition dynamics as primary outcomes rather than only as consequences of scalar reading times.

\paragraph{Scanpaths and gaze dynamics.}
A scanpath is the temporally ordered sequence of gaze locations \citep{notonstark1971}. Recent computational work has modeled scanpaths for reader identification, task inference, and generation \citep{landwehr2014,scandl2023,shubi2025,li2026}. Scanpath-conditioned surprisal defines an information state from what a reader has actually accessed \citep{mooneyho2026}. Here the direction of conditioning is reversed: lexical information at the current visit is used to predict how the scanpath changes next.

\paragraph{Latent-state models.}
HMMs provide a compact representation of recurrent sequential patterns, while HSMMs make state duration explicit \citep{zucchini2016,pohle2017}. Flexible Bayesian state models can reduce reliance on a single fixed $K$, but a good posterior predictive fit does not guarantee that state identities are unique or psychologically interpretable. I therefore evaluate finite-state generalization, posterior predictive adequacy, effective state complexity, and cross-initialization state alignment separately.

\section{Data and Predictors}
\subsection{Natural reading corpus}
The stimuli are Japanese newspaper articles from the Nikkei Newspaper Article Open Corpus \citep{asahara2023nikkei}. The analysis contains 29 participants, 142 sessions, 64 articles, and 3,391 scanpaths. Consecutive fixations on the same bunsetsu are grouped into a \emph{visit}; leaving and later returning creates a new visit. The raw state table contains 128,435 visits, including 122,093 bunsetsu visits, 78,021 first-exposure visits, and 44,072 revisits. The transition table contains 175,166 visit-to-visit transitions.

\begin{table}[t]
\centering
\small
\begin{tabular}{lr}
\toprule
Quantity & Count \\
\midrule
Participants & 29 \\
Sessions & 142 \\
Articles & 64 \\
Scanpaths & 3,391 \\
All-state visits & 128,435 \\
Bunsetsu visits & 122,093 \\
First-exposure visits & 78,021 \\
Revisits & 44,072 \\
Transitions & 175,166 \\
Unique bunsetsu IDs & 6,555 \\
\bottomrule
\end{tabular}
\caption{Scale of the natural-reading dataset.}
\label{tab:data-scale}
\end{table}

\begin{figure}[t]
\centering
\includegraphics[width=.96\linewidth]{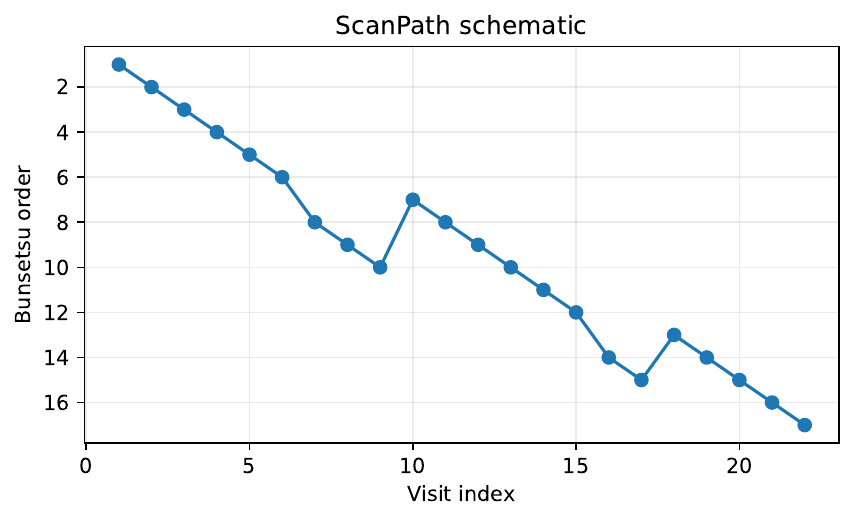}
\caption{Schematic scanpath representation. Local duration summaries retain how long a region was read, whereas a scanpath also retains the order of forward moves, skips, regressions, and returns.}
\label{fig:scanpath}
\end{figure}

\subsection{Frequency and surprisal}
Bunsetsu frequency is derived from short-unit-word (SUW) lexical frequency information and aggregated to the bunsetsu level. The log-likelihood scale is oriented such that values closer to zero correspond to higher frequency; throughout the paper, a $+1$ SD contrast is reported in the \emph{higher-frequency} direction. Main analyses control for bunsetsu length, and sensitivity analyses use per-character SUW frequency, a length-residualized SUW measure, and long-unit-word (LUW) frequency.

Bunsetsu surprisal is computed with the causal base model \texttt{llm-jp/llm-jp-4-8b-base} \citep{llmjp4modelcard2026}. Token surprisals are aligned to bunsetsu spans and summed in bits. Frequency and surprisal are related but not interchangeable: item-level frequency correlates strongly with bunsetsu length and more moderately with surprisal. Structural and layout controls therefore remain explicit in all sequential comparisons.

\section{RQ1: Where Does Frequency Appear in the Scanpath?}
\subsection{Mixed-effects analysis}
Continuous duration and distance outcomes are modeled on the log scale with linear mixed-effects models; binary outcomes use logit mixed models, and extra-visit count uses a count model. The primary predictor is standardized frequency, with surprisal, bunsetsu length, trial progression, and screen line/column included as covariates. Random effects vary by outcome and are simplified only when necessary for convergence.

\subsection{Local processing, rereading, and movement}
Higher frequency strongly reduces local processing time. A $+1$ SD change in the high-frequency direction shortens first fixation by 7.13\%, first visit by 15.02\%, and total dwell by 24.46\%. It also reduces multiple fixation, revisit, and extra visits. However, the movement results are not a monotonic extension of local ease: regression initiation \emph{increases} (OR=1.231), while the probability that a high-frequency bunsetsu is the target of a regression decreases (OR=.658). Forward skipping shows no clear frequency effect.

\begin{table*}[t]
\centering
\small
\begin{tabular}{llrrrr}
\toprule
Domain & Outcome & $\beta$ & SE & 95\% CI ($\beta$) & Effect \\
\midrule
Early & First fixation & -.0740 & .0050 & [-.0839,-.0641] & -7.13\% \\
Early & First visit & -.1627 & .0115 & [-.1859,-.1396] & -15.02\% \\
Cumulative & Total dwell & -.2805 & .0119 & [-.3042,-.2568] & -24.46\% \\
Early & Multiple fixation & -.5378 & .0449 & [-.6257,-.4499] & OR .584 \\
Rereading & Revisit & -.4346 & .0320 & [-.4974,-.3718] & OR .648 \\
Rereading & Extra visits & -.2934 & .0162 & [-.3252,-.2615] & RR .746 \\
Rereading & Revisit lag & .0446 & .0102 & [.0244,.0647] & +4.56\% \\
Movement & Regression initiation & .2081 & .0317 & [.1461,.2702] & OR 1.231 \\
Movement & Regression target & -.4193 & .0378 & [-.4934,-.3451] & OR .658 \\
Movement & Regression distance & .0600 & .0120 & [.0364,.0835] & +6.18\% \\
Movement & Skip-forward initiation & .0251 & .0454 & [-.0639,.1141] & OR 1.025 (n.s.) \\
Movement & Saccade amplitude & .0345 & .0077 & [.0193,.0498] & +3.51\% \\
\bottomrule
\end{tabular}
\caption{Effects of a $+1$ SD change toward higher frequency. Continuous outcomes are transformed from the log scale; binary/count outcomes are summarized as OR/RR.}
\label{tab:freq-effects}
\end{table*}

\begin{figure*}[t]
\centering
\includegraphics[width=.78\textwidth]{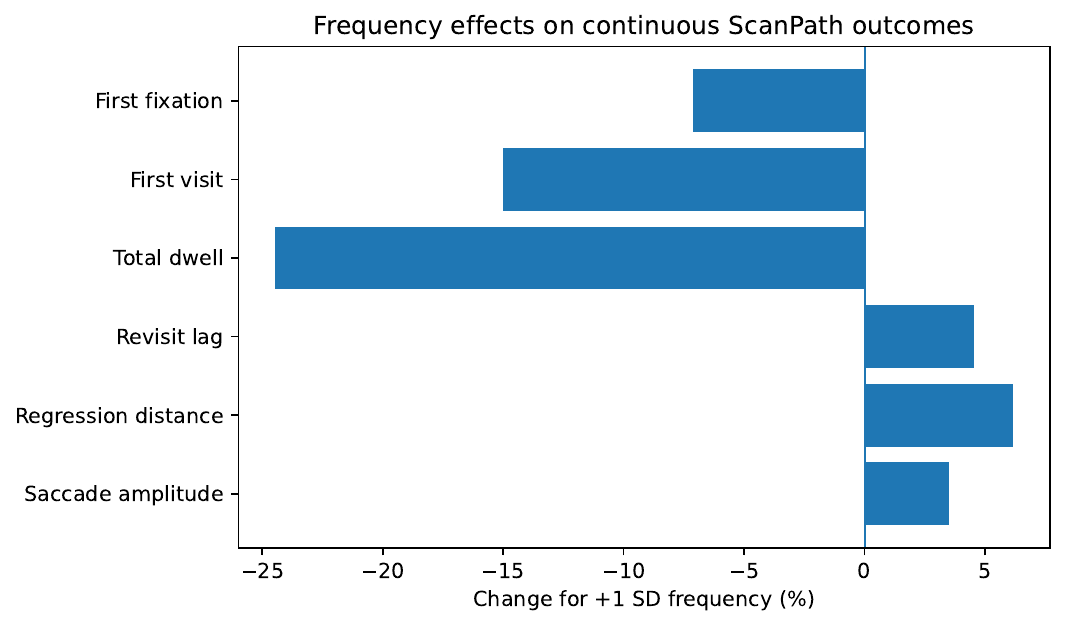}
\caption{Frequency effects on continuous scanpath outcomes. Negative values indicate shorter processing; positive values indicate increases.}
\label{fig:freq-cont}
\end{figure*}

\begin{figure*}[t]
\centering
\includegraphics[width=.78\textwidth]{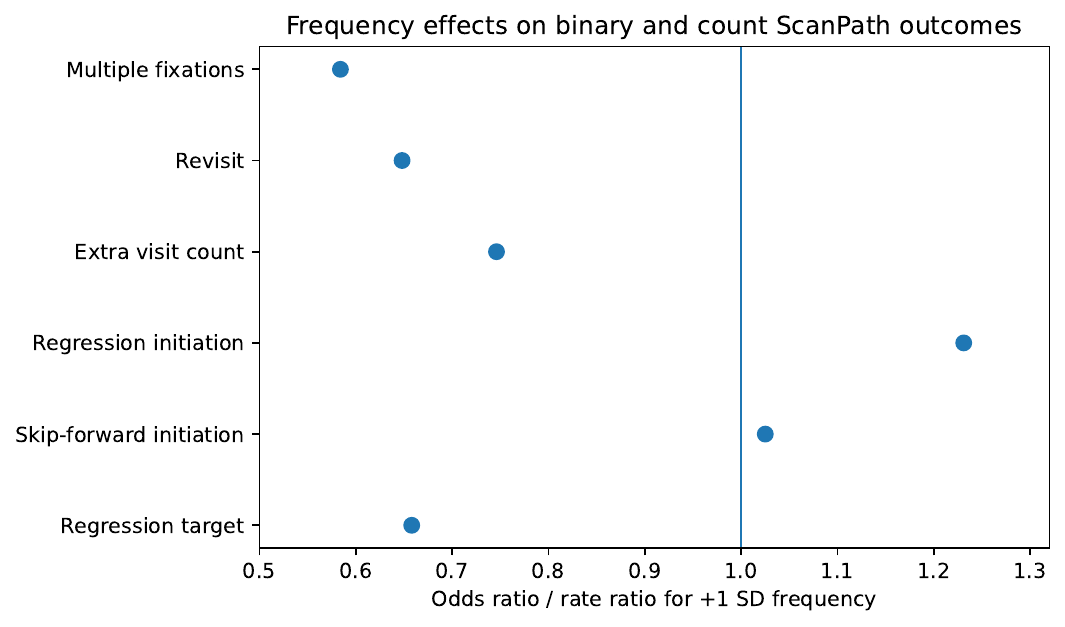}
\caption{Frequency effects on binary/count outcomes. The opposite directions for regression initiation and regression target are central to the interpretation.}
\label{fig:freq-ratio}
\end{figure*}

For first-visit duration, a frequency-by-surprisal interaction improves fit ($\chi^2(1)=69.92$, $p<2.2\times10^{-16}$; $N=76{,}490$), with interaction coefficient $\beta=.01663$ (SE=.001985). This interaction is outcome-specific: as shown below, the analogous interaction does not generalize consistently for latent-state transitions.

\section{Sequential Modeling Framework}
\subsection{Finite HMM and HSMM}
Let $y_{1:T}$ denote a visit sequence and $z_t\in\{1,\dots,K\}$ its latent state. A standard HMM uses
\begin{align}
p(z_t\mid z_{t-1}) &= A_{z_{t-1},z_t},\\
p(y_t\mid z_t=k) &= f_k(y_t;\theta_k).
\end{align}
An HSMM adds an explicit state-duration distribution, allowing durations to depart from the geometric form implied by HMM self-transitions. The observation vector summarizes movement, visit duration, fixation count, and related gaze features.

\subsection{Covariate-conditioned transitions}
For RQ3, the transition probability is allowed to depend on source-visit predictors:
\begin{equation}
\begin{aligned}
\eta_{ij,t} &= \alpha_{ij}+x_t^\top\beta_{ij},\\
P(z_{t+1}=j\mid z_t=i,x_t) &= \frac{\exp(\eta_{ij,t})}{\sum_{j'}\exp(\eta_{ij',t})}.
\end{aligned}
\end{equation}
A two-stage procedure first estimates a state/emission representation and then conditions transition probabilities on frequency, surprisal, length, trial, line, and column. This is computationally convenient but does not fully propagate first-stage state uncertainty, so multi-start diagnostics are reported explicitly.

\begin{figure}[t]
\centering
\includegraphics[width=\linewidth]{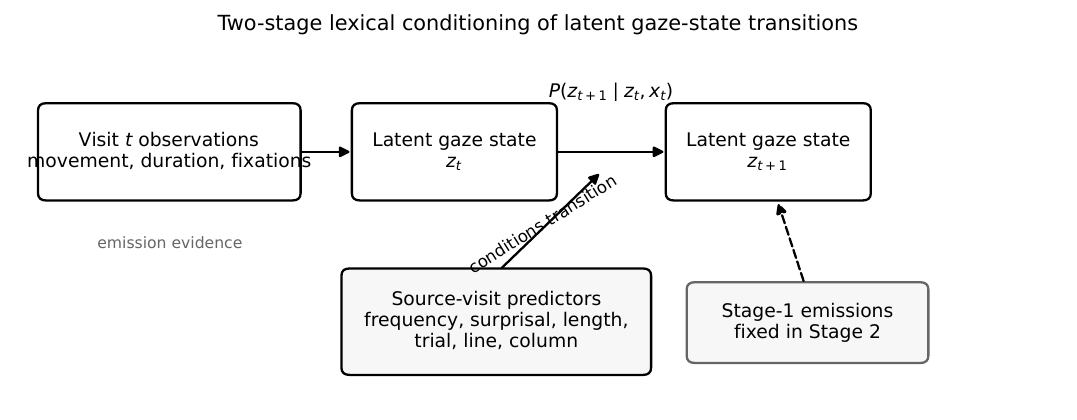}
\caption{Two-stage conditioned-transition analysis. Stage 1 estimates a latent gaze representation; Stage 2 asks whether lexical and structural predictors improve prediction of the next state.}
\label{fig:conditioned-overview}
\end{figure}

\subsection{Held-out predictive evaluation}
Participant-held-out evaluation removes one reader at a time; article-held-out evaluation removes one article at a time. Models and preprocessing are refit on each training set. For a larger model $M_1$ and smaller model $M_0$,
\begin{equation}
\dLPD=\sum_h\{\mathrm{LPD}_h(M_1)-\mathrm{LPD}_h(M_0)\}.
\end{equation}
Positive values indicate improved held-out prediction. I report cumulative $\dLPD$, the standard error of fold differences, and the number of held-out groups with positive improvement. Raw LPD values are not compared across model families that predict different targets.

\section{RQ2: Are Latent Gaze States Stable?}
\subsection{Finite HMM versus HSMM}
The finite-model analysis uses 118,702 observations and explores $K=2$--15. Full-data BIC improves to the upper search bound for both model families. At $K=15$, HMM BIC is $-209054.01$ and HSMM BIC is $-205683.27$. The key conclusion is therefore not that 15 is a true cognitive state count, but that complexity does not reach an interior optimum within the explored range.

\begin{figure*}[t]
\centering
\includegraphics[width=.80\textwidth]{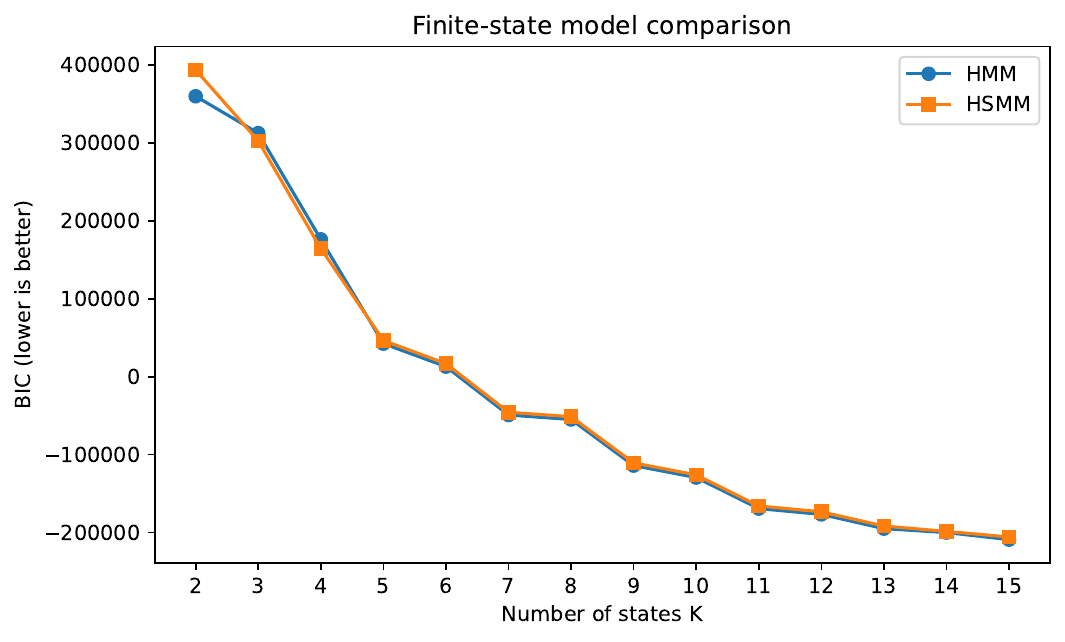}
\caption{Full-data BIC for finite HMM and HSMM models. Both improve to the upper search bound $K=15$.}
\label{fig:bic}
\end{figure*}

Held-out prediction favors the HMM under the specifications tested here. With $K$ selected inside each training fold by BIC, HSMM minus HMM cumulative LPD is $-1350.59$ (SE=350.67) for participant-held-out evaluation and $-1401.07$ (SE=405.44) for article-held-out evaluation. Fixed-$K=15$ comparisons show the same pattern.

\begin{table}[t]
\centering
\small
\resizebox{\linewidth}{!}{%
\begin{tabular}{lrrr}
\toprule
Evaluation & HMM LPD/obs & HSMM LPD/obs & HSMM$-$HMM (SE) \\
\midrule
Participant, fixed $K=15$ & .863 & .852 & -1326.73 (350.89) \\
Article, fixed $K=15$ & .885 & .874 & -1392.90 (407.48) \\
Participant, fold-BIC $K$ & .863 & .852 & \textbf{-1350.59 (350.67)} \\
Article, fold-BIC $K$ & .886 & .875 & \textbf{-1401.07 (405.44)} \\
\bottomrule
\end{tabular}}
\caption{Primary held-out HMM/HSMM comparisons. Negative HSMM$-$HMM values favor HMM.}
\label{tab:hmm-heldout}
\end{table}

\begin{figure*}[t]
\centering
\includegraphics[width=.76\textwidth]{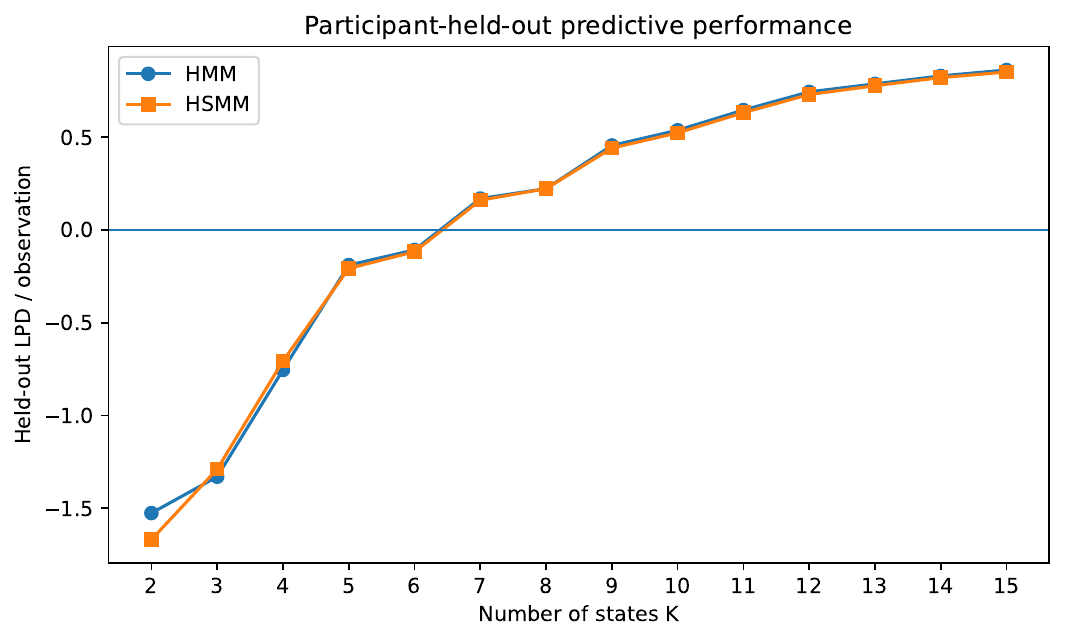}
\caption{Participant-held-out predictive performance across fixed state counts.}
\label{fig:participant-heldout}
\end{figure*}

\begin{figure*}[t]
\centering
\includegraphics[width=.76\textwidth]{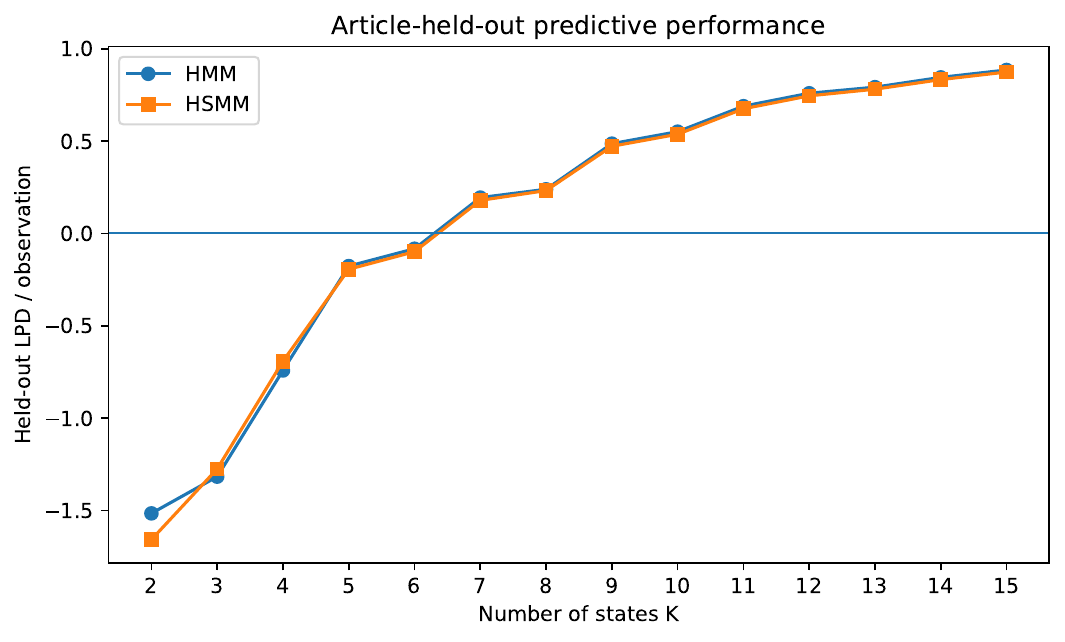}
\caption{Article-held-out predictive performance across fixed state counts.}
\label{fig:article-heldout}
\end{figure*}

This does not establish that duration structure is irrelevant to eye movements. It states only that, for the duration and emission families used here, the extra HSMM structure does not improve generalization to new readers or articles.

\subsection{Bayesian nonparametric sensitivity}
The Bayesian analysis uses 118,676 observations in 3,333 sequences. Emission specification matters strongly. A Gaussian-only HMM places only 5 of 11 chosen summary statistics inside the 90\% posterior predictive interval, whereas a mixed-emission HDP-HMM at truncation $K=8$ and a PYP-HMM at $K=20$ reach 11/11.

\begin{figure}[t]
\centering
\includegraphics[width=.98\linewidth]{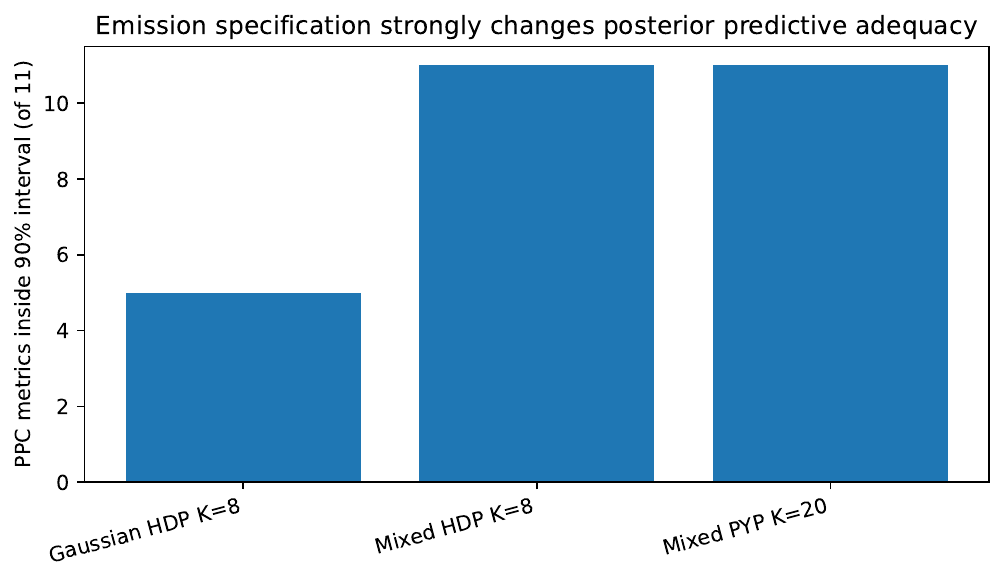}
\caption{Posterior predictive adequacy depends on emission specification. Mixed emissions reproduce all 11 monitored summaries within the 90\% PPC interval.}
\label{fig:ppc}
\end{figure}

Good predictive adequacy does not imply a uniquely identified state inventory. Under the Pitman--Yor model, effective state count grows from 5.81 at $K=8$ to 12.98 at $K=20$, and the $K=18\rightarrow20$ increment is still 1.01, above the prespecified plateau tolerance of .50. The minimum aligned state-profile correlation is below .80 for every truncation, including .633 at $K=20$.

\begin{table}[t]
\centering
\small
\begin{tabular}{rrrrr}
\toprule
$K$ & Eff. states & Supported & Largest wt. & Tail med. \\
\midrule
8 & 5.81 & 7.46 & .275 & .056 \\
10 & 7.24 & 9.98 & .243 & .062 \\
12 & 8.01 & 11.56 & .233 & .134 \\
14 & 9.21 & 13.55 & .233 & .029 \\
16 & 10.96 & 14.77 & .209 & .091 \\
18 & 11.96 & 17.92 & .217 & .051 \\
20 & 12.98 & 18.80 & .209 & .022 \\
\bottomrule
\end{tabular}
\caption{Pitman--Yor truncation sensitivity. State complexity continues to increase through $K=20$.}
\label{tab:pyp}
\end{table}

\begin{figure*}[t]
\centering
\includegraphics[width=.72\textwidth]{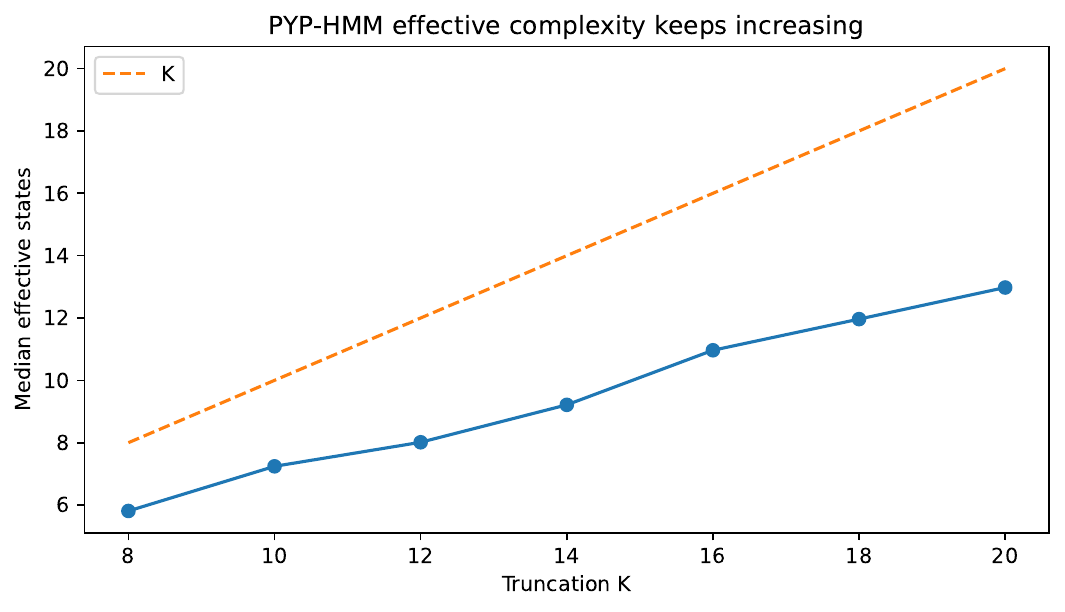}
\caption{Effective state count under increasing Pitman--Yor truncation.}
\label{fig:pyp-eff}
\end{figure*}

\begin{figure}[t]
\centering
\includegraphics[width=.98\linewidth]{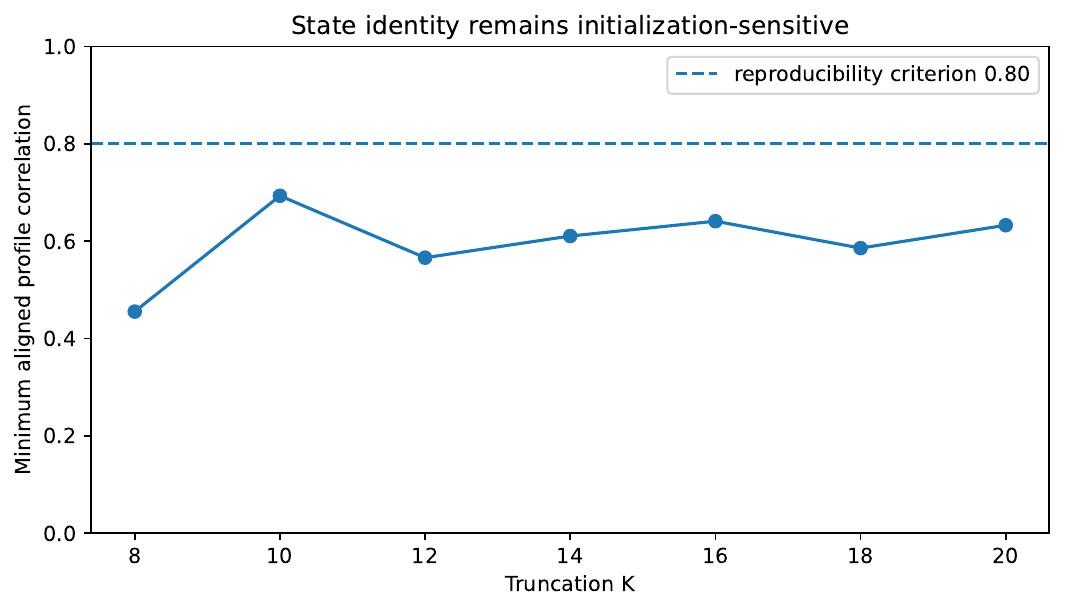}
\caption{Cross-initialization state-profile alignment. The dashed .80 reference is not reached at any truncation.}
\label{fig:pyp-align}
\end{figure}

The methodological lesson is central to the paper: a latent model can reproduce observed distributions well and still fail to identify a unique set of cognitive states. I therefore use latent states as predictive representations rather than as a fixed inventory of psychological modes.

\section{RQ3: Does Lexical Information Predict the Next Gaze Dynamics?}
\subsection{Conditioned HMM}
The primary conditioned HMM uses $K=5$ as a practical coarse representation, not as an estimate of the true number of cognitive states. After covariate filtering and segmentation, the analysis contains 116,229 observations in 5,342 contiguous sequence segments. C0 contains length, trial, line, and column; CF and CS add frequency and surprisal separately; M4 adds both; M5 adds their interaction.

\begin{table}[t]
\centering
\small
\begin{tabular}{ll}
\toprule
Model & Transition predictors \\
\midrule
M0 & homogeneous \\
C0 & length + trial + line + column \\
CF & C0 + frequency \\
CS & C0 + surprisal \\
M4 & C0 + frequency + surprisal \\
M5 & M4 + frequency $\times$ surprisal \\
\bottomrule
\end{tabular}
\caption{Primary conditioned-HMM model family.}
\label{tab:models06}
\end{table}

In full data, C0 has log likelihood $-169185.9$, compared with $-169101.4$ for CF, $-169145.8$ for CS, $-169065.2$ for M4, and $-169036.8$ for M5. Relative to C0, frequency adds +84.48 LPD, surprisal +40.12, and the joint additive model +120.69.

Multi-start diagnostics qualify the state interpretation. All six Stage-1 starts satisfy the formal convergence criterion, but one reaches a much lower objective (about 1304 below the best). The remaining high-objective solutions cluster more closely, and Stage-2 M4 coefficients are stable conditional on the selected high-objective state representation. The analysis therefore conditions lexical effects on a chosen predictive representation rather than claiming that every initialization recovers an identical five-state inventory.

\begin{figure*}[t]
\centering
\includegraphics[width=.76\textwidth]{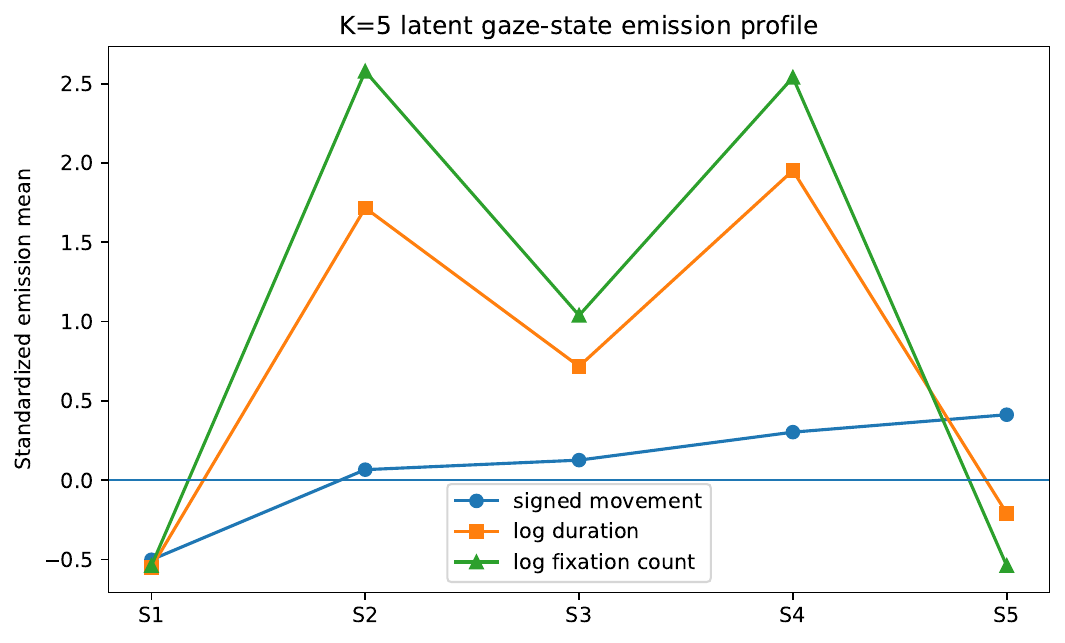}
\caption{Emission profile of the selected $K=5$ conditioned-HMM representation. Labels are descriptive, not fixed cognitive categories.}
\label{fig:state5}
\end{figure*}

Held-out evaluation supports a robust additive lexical contribution. M4$-$C0 yields $+70.85$ LPD (SE=18.72) for unseen participants, improving 22/29 folds, and $+56.48$ (SE=27.46) for unseen articles, improving 39/64. Frequency alone is the larger component in this latent representation; the interaction does not show consistent generalization.

\begin{table*}[t]
\centering
\small
\begin{tabular}{lrrr|rrr}
\toprule
& \multicolumn{3}{c}{Participant held out} & \multicolumn{3}{c}{Article held out} \\
Contrast & $\dLPD$ & SE & Improved & $\dLPD$ & SE & Improved \\
\midrule
Frequency $\mid$ controls & 57.23 & 15.75 & 22/29 & 47.88 & 21.19 & 39/64 \\
Surprisal $\mid$ controls & 16.87 & 9.81 & 17/29 & 12.30 & 12.10 & 32/64 \\
Surprisal $\mid$ frequency & 13.62 & 9.81 & 18/29 & 8.60 & 10.89 & 30/64 \\
Frequency $\mid$ surprisal & 53.97 & 14.77 & 24/29 & 44.18 & 20.35 & 39/64 \\
Freq.+surpr. $\mid$ controls & \textbf{70.85} & \textbf{18.72} & \textbf{22/29} & \textbf{56.48} & \textbf{27.46} & \textbf{39/64} \\
Interaction $\mid$ additive & 4.10 & 8.46 & 11/29 & -15.30 & 15.41 & 33/64 \\
\bottomrule
\end{tabular}
\caption{$K=5$ conditioned-HMM held-out lexical gains.}
\label{tab:heldout06}
\end{table*}

\begin{figure*}[t]
\centering
\includegraphics[width=.80\textwidth]{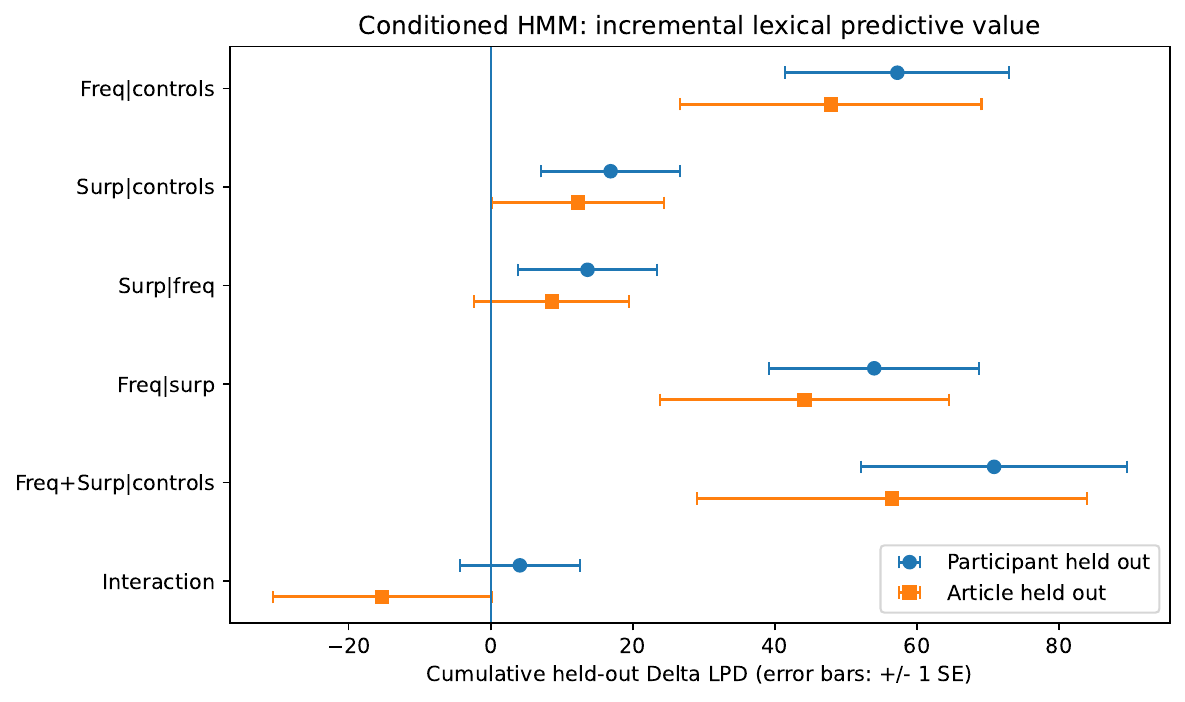}
\caption{Held-out incremental lexical predictive value in the conditioned HMM. Error bars show $\pm1$ SE of fold differences.}
\label{fig:heldout06}
\end{figure*}

A $K=10$ sensitivity analysis uses the same 116,229 observations and yields M4$-$C0 = 412.14 LPD (.003546/obs), larger than the $K=5$ per-observation gain (.001039/obs). The lexical contribution is therefore not specific to the five-state representation.

\begin{figure}[t]
\centering
\includegraphics[width=.98\linewidth]{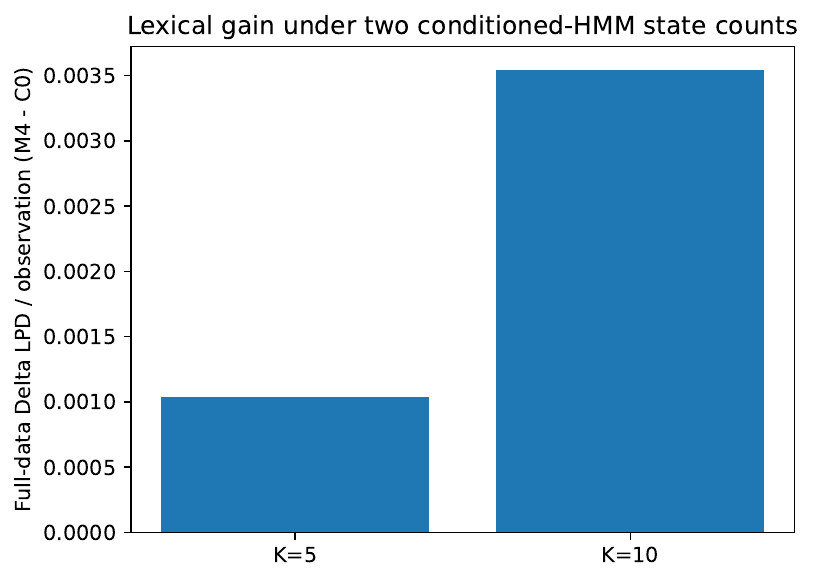}
\caption{Full-data lexical gain per observation for $K=5$ and $K=10$ conditioned HMMs.}
\label{fig:ksens}
\end{figure}

\subsection{Observed-movement baseline}
To test whether the lexical signal depends on latent-state construction, I directly predict the next movement class: \textsc{next}, \textsc{skip}, \textsc{regression}, or \textsc{same-after-gap}. The first-order Markov baseline additionally conditions on the previous observed movement class, providing a strong state-free sequential control.

\begin{table}[t]
\centering
\small
\begin{tabular}{lrr}
\toprule
Class & $n$ & Proportion \\
\midrule
next & 51,590 & .4439 \\
skip & 33,252 & .2861 \\
regression & 30,861 & .2655 \\
same-after-gap & 526 & .0045 \\
\bottomrule
\end{tabular}
\caption{Observed next-movement classes in the 116,229-observation analysis set.}
\label{tab:move06c}
\end{table}

\begin{figure}[t]
\centering
\includegraphics[width=.98\linewidth]{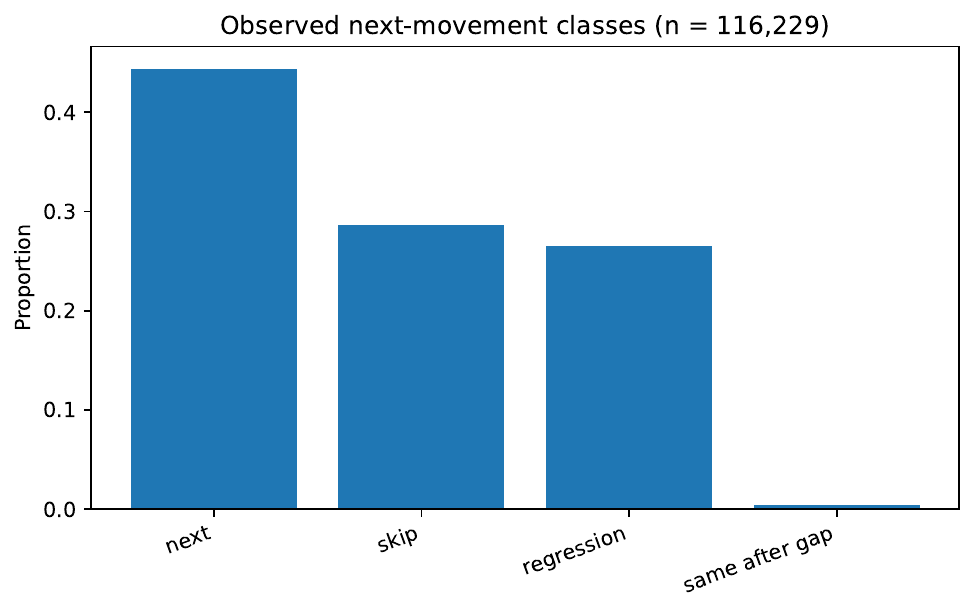}
\caption{Distribution of observed next-movement classes.}
\label{fig:movedist}
\end{figure}

Previous movement is itself highly predictive, but lexical information still adds held-out value. In the observed-Markov model, frequency plus surprisal improves participant-held-out LPD by +252.01 (SE=40.07; 26/29 improved) and article-held-out LPD by +231.81 (SE=74.60; 48/64 improved). In contrast to the latent HMM, surprisal is the larger incremental component for this coarse movement target.

\begin{table*}[t]
\centering
\small
\begin{tabular}{lrrr|rrr}
\toprule
& \multicolumn{3}{c}{Participant held out} & \multicolumn{3}{c}{Article held out} \\
Contrast & $\dLPD$ & SE & Improved & $\dLPD$ & SE & Improved \\
\midrule
Frequency & 53.19 & 25.30 & 18/29 & 40.75 & 35.45 & 40/64 \\
Surprisal & 222.32 & 29.10 & 27/29 & 215.08 & 60.58 & 47/64 \\
Frequency+surprisal & \textbf{252.01} & \textbf{40.07} & \textbf{26/29} & \textbf{231.81} & \textbf{74.60} & \textbf{48/64} \\
Interaction & 102.49 & 26.03 & 22/29 & 66.55 & 63.27 & 42/64 \\
Previous movement & 2675.11 & 326.90 & 29/29 & 2659.17 & 661.15 & 55/64 \\
\bottomrule
\end{tabular}
\caption{Held-out lexical gains for the observed first-order Markov movement model.}
\label{tab:06c-heldout}
\end{table*}

\begin{figure*}[t]
\centering
\includegraphics[width=.80\textwidth]{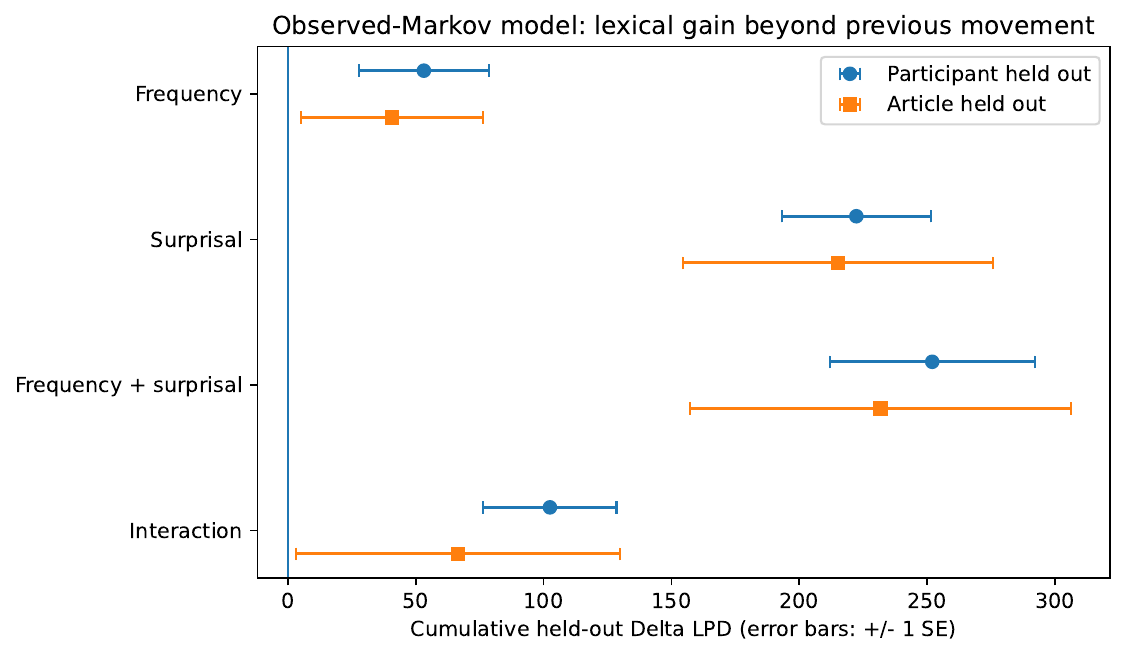}
\caption{Held-out lexical gain after conditioning on previous observed movement.}
\label{fig:markovgain}
\end{figure*}

The absolute $\dLPD$ values in Tables~\ref{tab:heldout06} and \ref{tab:06c-heldout} must not be compared as a model-family ranking: the HMM predicts a richer latent sequence involving movement, duration, and fixation count, whereas the observed model predicts a four-class movement outcome. The common conclusion is that lexical information improves held-out sequential prediction under both representations.

\subsection{Frequency and surprisal shift movement differently}
The state-free model also clarifies effect direction. A $+1$ SD increase in frequency shifts average probability away from \textsc{next} and toward \textsc{regression}, whereas a $+1$ SD increase in surprisal produces approximately the opposite shift. This mirrors the RQ1 result that high-frequency regions can be easy to process locally yet more likely to serve as regression sources.

\begin{figure*}[t]
\centering
\includegraphics[width=.76\textwidth]{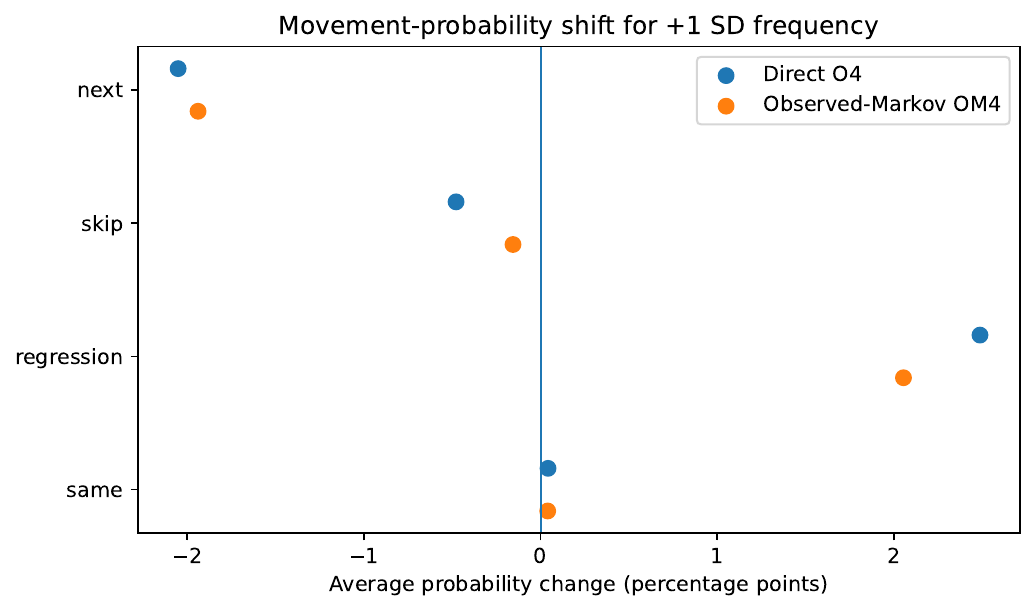}
\caption{Average movement-probability shift for a $+1$ SD increase in frequency.}
\label{fig:shiftfreq}
\end{figure*}

\begin{figure*}[t]
\centering
\includegraphics[width=.76\textwidth]{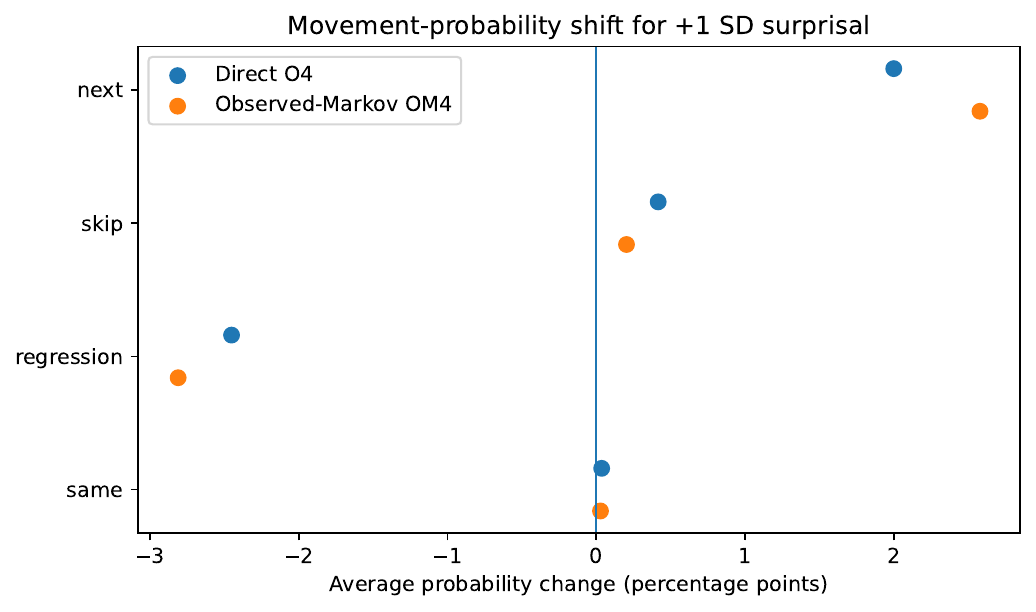}
\caption{Average movement-probability shift for a $+1$ SD increase in surprisal.}
\label{fig:shiftsurp}
\end{figure*}

\begin{table}[t]
\centering
\small
\begin{tabular}{lrrrr}
\toprule
& \multicolumn{2}{c}{Frequency} & \multicolumn{2}{c}{Surprisal} \\
Class & Direct & Markov & Direct & Markov \\
\midrule
next & -2.051 & -1.938 & +1.999 & +2.579 \\
skip & -.478 & -.156 & +.416 & +.203 \\
regression & +2.487 & +2.054 & -2.451 & -2.810 \\
same & +.042 & +.040 & +.036 & +.028 \\
\bottomrule
\end{tabular}
\caption{Average probability shifts in percentage points for $+1$ SD predictor changes.}
\label{tab:shifts}
\end{table}

\section{Discussion}
\subsection{Local ease is not the same as forward movement}
The strongest local frequency effects are the reductions in first-visit and total-dwell time, but forward skipping shows no clear effect and regression initiation moves in the opposite direction. Reading a region quickly therefore does not imply that the next eye movement becomes uniformly more forward. A useful interpretation must separate local processing completion from target selection and integration demands.

\subsection{Latent states are predictive tools, not fixed labels}
Finite HMM/HSMM fits improve up to the explored upper bound, and Bayesian effective state complexity continues to grow with truncation. At the same time, mixed emissions yield excellent posterior predictive adequacy. These facts are compatible: a latent representation can be a useful predictive summary without providing a uniquely identifiable list of cognitive modes. The HMM advantage over the HSMM should likewise be read narrowly, as a property of the present model family and held-out task rather than evidence that semi-Markov structure is absent from eye movements.

\subsection{Frequency and surprisal are representation dependent}
Frequency is the larger component in the conditioned latent-state HMM, whereas surprisal is the larger component for directly observed movement classes. This suggests that long-term lexical familiarity and context-specific expectation are not merely noisy measurements of a single predictability axis. Their relative importance depends on what aspect of gaze behavior is being predicted.

\subsection{Why held-out evaluation matters}
In flexible sequential models, training likelihood almost always improves as predictors or states are added. Participant-held-out evaluation tests reader generality; article-held-out evaluation tests text generality. The positive additive lexical gains in both the conditioned HMM and observed-Markov model show that the core result is not confined to a particular reader or article, although improved-fold proportions below 100\% also show genuine heterogeneity.

\section{Conclusion}
Lexical predictability shapes Japanese scanpaths at multiple levels. Higher-frequency bunsetsu receive less local processing and fewer revisits, yet they are more likely to launch a regression and less likely to be its destination. Finite and Bayesian latent-state analyses show that gaze dynamics can be compactly modeled, but the number and identity of latent states are not uniquely determined. Most importantly, frequency and surprisal improve held-out prediction of the next gaze dynamics beyond structural and layout controls, both for latent multimodal state transitions and for directly observed movement after conditioning on previous movement. The predictive signal is robust; the psychological interpretation of individual latent states should remain cautious.

\section{Limitations}
The analyses are observational and do not establish causal effects of frequency or surprisal. Bunsetsu frequency aggregates lexical information across multiple short-unit words and is correlated with length and other linguistic properties despite explicit controls and sensitivity analyses. Surprisal depends on one causal language model and tokenizer. The two-stage conditioned HMM does not propagate all uncertainty in the first-stage state representation. Participant- and article-held-out evaluation remain within one corpus, genre, display regime, and participant population. Finally, the HMM and observed-movement models predict different outcomes, so their raw LPD gains cannot be compared as if they were competing on the same target.

\section{Ethical Considerations}
The eye-tracking data were collected from human participants under protocols reviewed and approved by the relevant institutional ethics committees. The analysis uses de-identified behavioral records. The newspaper stimuli come from a licensed/open research corpus; derived lexical frequency information follows the usage conditions of the underlying lexical resource. No attempt is made to identify participants from their eye movements.

\bibliography{references,j_scanpath_refs,j_scanpath_refs_additional}

\appendix
\section{Additional Finite-State Diagnostics}
\subsection{Selected $K=15$ state descriptions}
The $K=15$ HSMM solution illustrates why state labels should remain descriptive. Some states are almost pure next, skip, or regression configurations, whereas others combine heavier local processing with mixed movement. Many decoded run lengths remain close to one visit, suggesting local gaze configurations rather than long-lived reading phases.

\begin{figure*}[t]
\centering
\includegraphics[width=.82\textwidth]{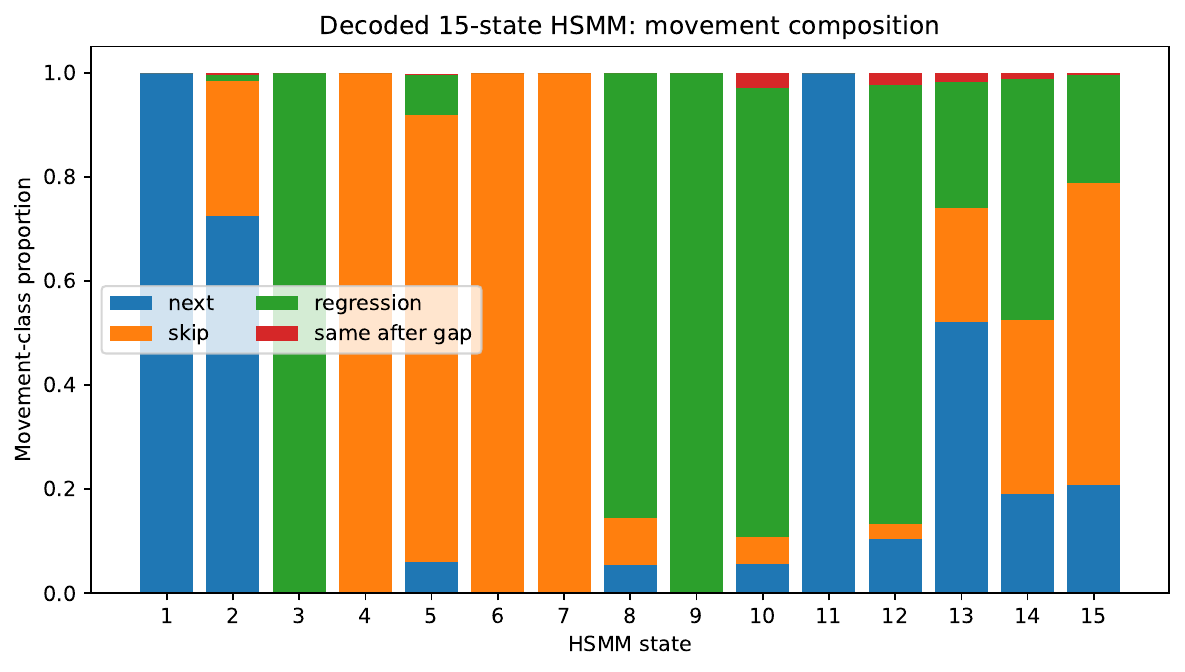}
\caption{Movement composition of the decoded $K=15$ HSMM states.}
\label{fig:state15-move}
\end{figure*}

\begin{figure}[t]
\centering
\includegraphics[width=.98\linewidth]{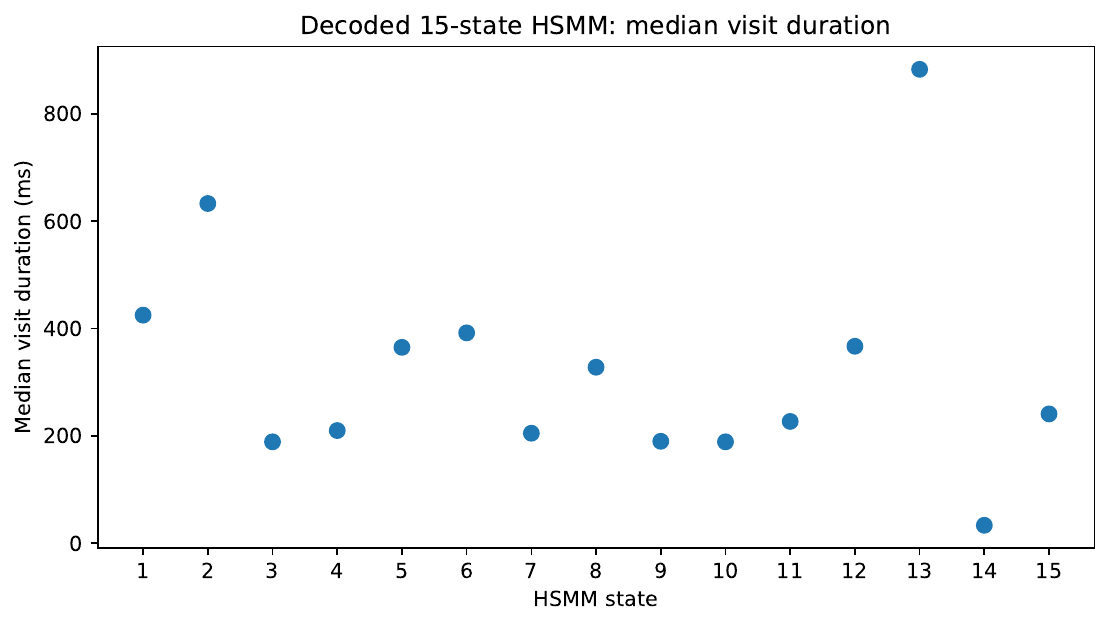}
\caption{Median visit duration by decoded $K=15$ HSMM state.}
\label{fig:state15-duration}
\end{figure}

\begin{figure}[t]
\centering
\includegraphics[width=.98\linewidth]{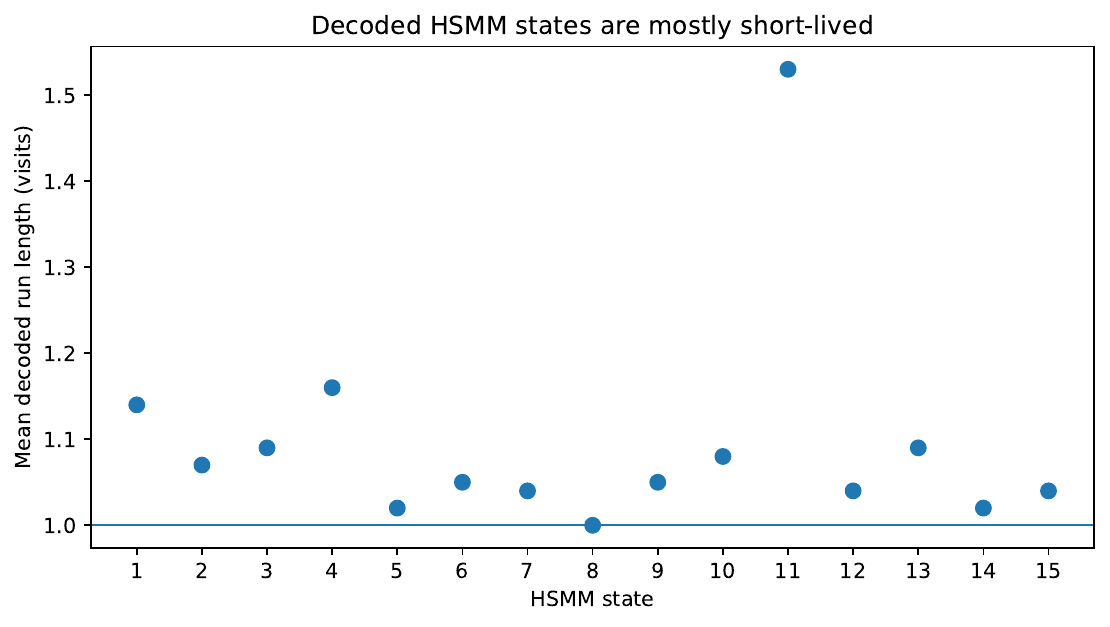}
\caption{Mean decoded run length by $K=15$ HSMM state.}
\label{fig:state15-run}
\end{figure}

\section{Additional Bayesian State Diagnostics}
At $K=20$, smoothed decoding confidence has mean .548 and median .545, with only .167 of observations above .7 confidence. PPC adequacy is nevertheless 11/11. This contrast reinforces the distinction between reproducing summary distributions and identifying unique state labels.

\begin{figure}[t]
\centering
\includegraphics[width=.98\linewidth]{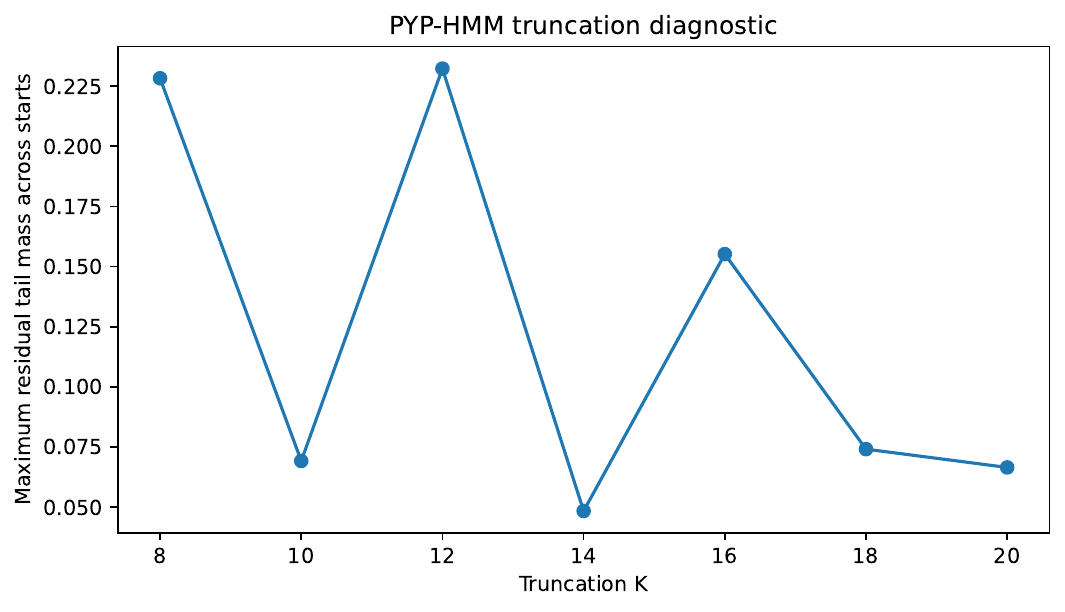}
\caption{Residual tail mass across Pitman--Yor truncations.}
\label{fig:pyp-tail}
\end{figure}

\section{Interpretive Guardrails}
To prevent over-interpretation of observational and latent-state results, Table~\ref{tab:guardrails} maps each main claim of this study to its supporting evidence and corresponding scope limits. In particular, it distinguishes held-out predictive utility from causal identification and fixed cognitive-state labels.

\begin{table*}[t]
\centering
\small
\begin{tabular}{p{.27\textwidth}p{.34\textwidth}p{.31\textwidth}}
\toprule
Claim & Evidence & Limitation \\
\midrule
Higher frequency reduces local processing & first fixation/visit, total dwell, multiple fixation, revisit, extra visits & Observational association, not causal manipulation \\
Frequency differs for regression source vs. target & initiation OR 1.231; target OR .658 & Syntactic/discourse causes are not fully isolated \\
HMM generalizes better than tested HSMM & participant/article held-out prediction & Depends on emission/duration family and search range \\
State count is not uniquely identified & upper-bound finite optimum, PYP complexity, low alignment & Latent representation can still be predictively useful \\
Lexical information predicts latent transitions & positive M4$-$C0 held-out gain & Conditional on the selected state representation \\
Lexical information predicts observed movement & positive joint gain over previous-movement Markov baseline & Different target from the latent HMM \\
\bottomrule
\end{tabular}
\caption{Main claims, supporting analyses, and interpretation limits.}
\label{tab:guardrails}
\end{table*}

\end{document}